\documentclass[sigconf,nonacm]{acmart}
\usepackage{xurl}

\begin{document}
\title[One-Step Beam Prediction for Vehicular mmWave Links]{One-Step LSTM Beam Prediction for Vehicular mmWave Links Using SUMO Mobility Traces}
\author{Md Aadnan Farhad}
\affiliation{\institution{The Ohio State University}\city{}\country{}}
\email{farhad.4@osu.edu}
\author{Guanqun Song}
\affiliation{\institution{The Ohio State University}\city{}\country{}}
\email{song.2107@osu.edu}
\author{Ting Zhu}
\affiliation{\institution{The Ohio State University}\city{}\country{}}
\email{zhu.3445@osu.edu}

\begin{abstract}
Directional millimeter-wave links require beam updates as vehicles move, and repeated beam training consumes airtime. We study whether a long short-term memory (LSTM) model can predict the next transmit beam from ten mobility observations sampled one second apart. We generate vehicle trajectories in SUMO, label each observation using a 32-direction geometric codebook, and evaluate on vehicles held out from training. At a one-second prediction horizon, the LSTM reaches 86.2\% top-1 accuracy and 105.4 Mbps of modeled mean throughput, compared with 81.1\% and 103.4 Mbps for last-beam reuse. Constant-velocity extrapolation performs best at approximately 93\% and 113.3 Mbps. The LSTM exceeds the best tested periodic sweep by 1.2 Mbps under the assumed sweep-slot overhead. These results establish a comparison point for mobility-based beam prediction and show the strength of a kinematic baseline when beam labels are determined by geometry.
\end{abstract}
\maketitle

\section{Introduction}

Millimeter-wave (mmWave) systems use directional array gain to sustain high-rate links~\cite{r01_rappaport2013,r03_heath2016,ranganCellular,rappaportModels}. For a roadside base station, vehicle movement changes the direction of departure and can make a previously selected beam stale. The rate of change depends on beamwidth and relative motion~\cite{vaCoherence,choiSensing}. Beam management therefore balances the airtime spent refreshing an alignment against the loss from retaining a stale beam. New Radio (NR) and IEEE 802.11ad provide concrete examples of beam measurement and training procedures~\cite{r02_3gpp38211,r04_3gpp38213,r05_giordani2019,r06_nitsche2014}.

Mobility telemetry offers a way to update the beam between measurements. A constant-velocity estimate can project the vehicle's position by one slot, while a sequence model can use a longer history to learn motion patterns. Position-aided training and beam tracking have both been studied in vehicular links~\cite{r07_va2019,r09_va2018,wangSituational,moraisGps,limTracking}. Whether a longer history improves the decision depends on the prediction horizon and on how the channel relates to that history.

\begin{figure}[t]
  \centering
  \includegraphics[width=\columnwidth]{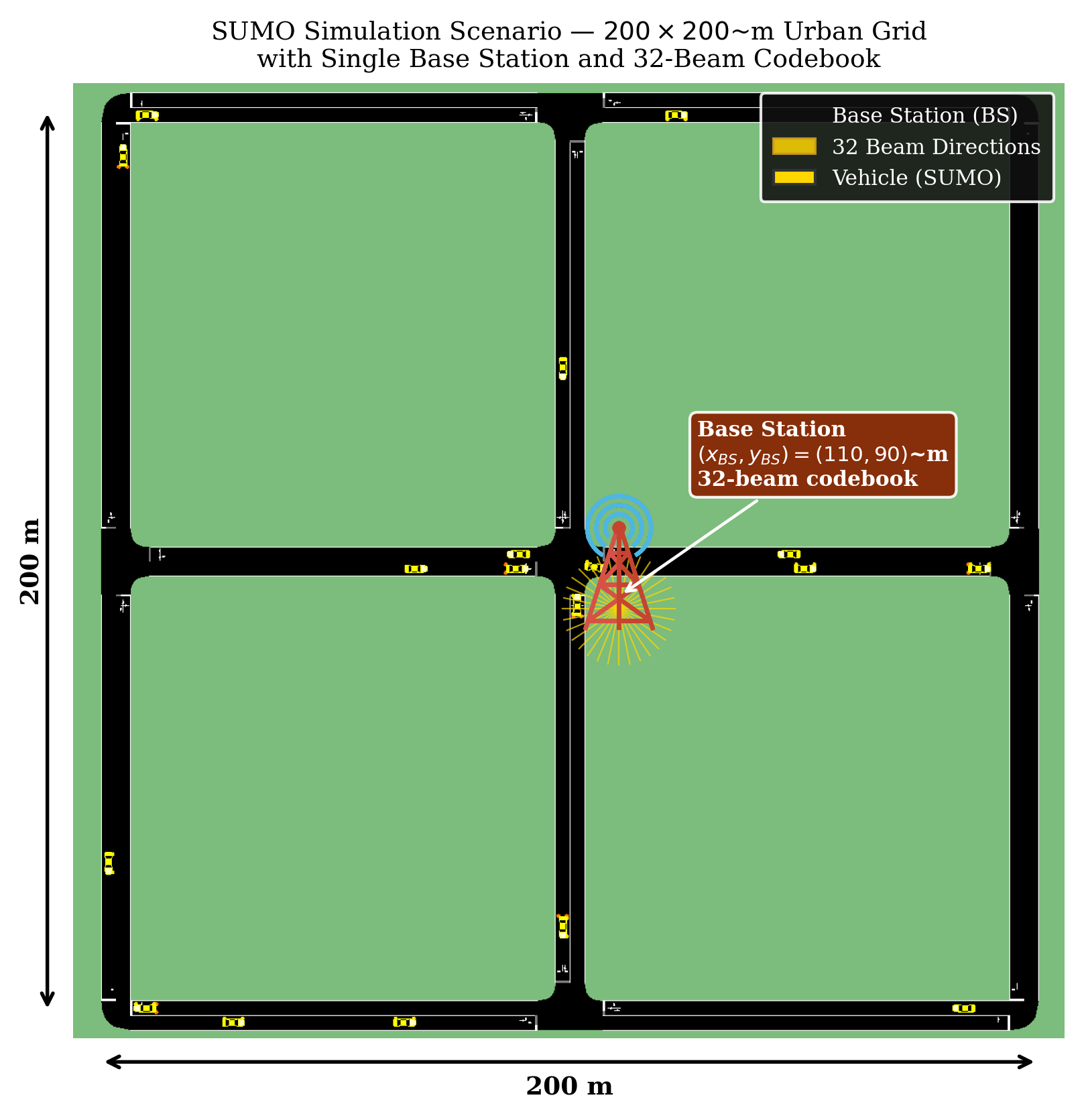}
  \caption{SUMO road grid with a single base station and a 32-direction beam codebook.}
  \Description{A 200 meter square road grid showing vehicle positions, a base station at coordinates 110 and 90 meters, and the beam directions radiating from that site.}
  \label{fig:sumo}
\end{figure}

We compare a one-step LSTM, last-beam reuse, and constant-velocity dead reckoning on held-out SUMO trajectories from the road grid in Figure~\ref{fig:sumo}. A geometric codebook keeps the target tied to vehicle motion, while a simple rate model distinguishes wrong-beam loss from periodic training airtime. This evaluation addresses two questions. Does the LSTM improve over reusing the last correct beam, and does it improve over explicit one-step extrapolation? It improves over beam reuse, but extrapolation yields the highest accuracy and modeled rate on the tested grid. The comparison makes dead reckoning a practical reference for subsequent studies with measured channels, noisier telemetry, or longer prediction horizons.

\begin{figure*}[t]
  \centering
  \includegraphics[width=.76\textwidth]{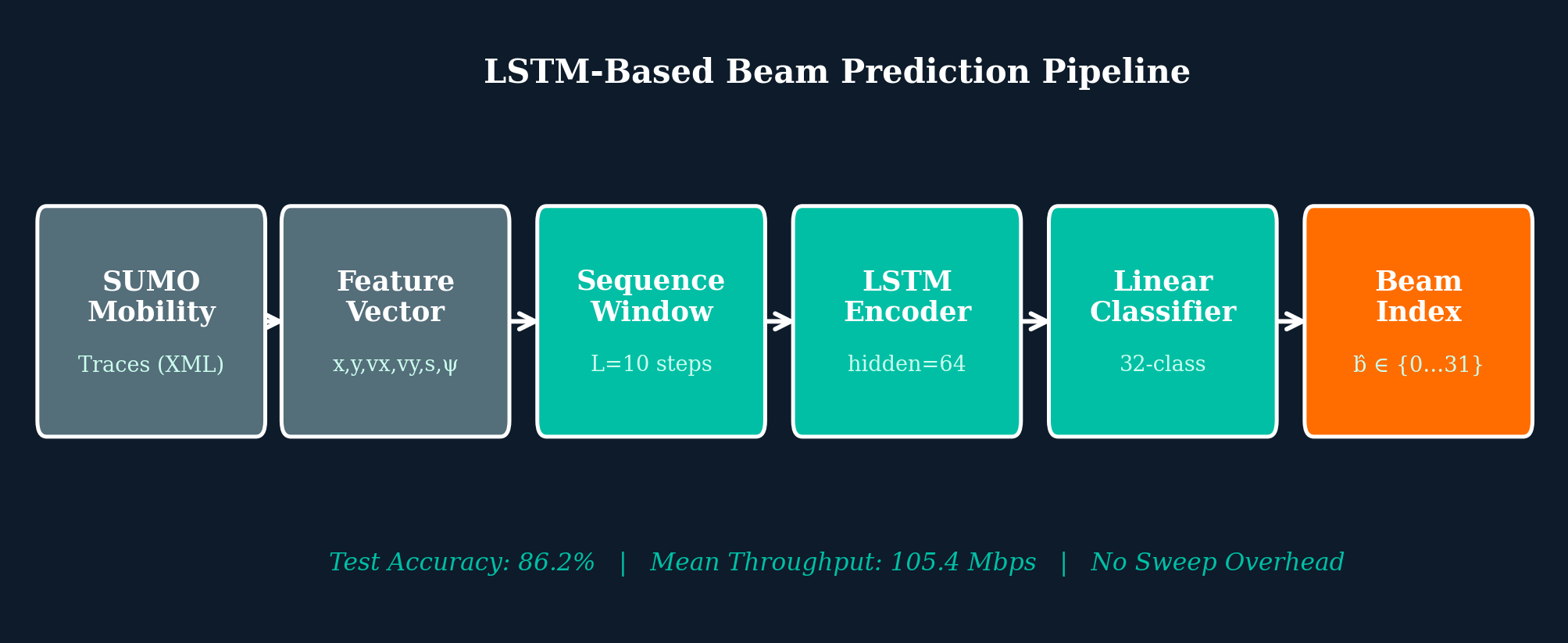}
  \caption{Prediction pipeline from SUMO trajectories to a 32-class beam decision.}
  \Description{Six boxes show mobility traces, feature extraction, a 10-step sequence window, a 64-unit LSTM encoder, a linear classifier, and the predicted beam index.}
  \label{fig:pipeline}
\end{figure*}

\section{Related Work}

\paragraph{From beam training to prediction.}
Beam training establishes an alignment and refreshes it as the link changes~\cite{r05_giordani2019,r06_nitsche2014}. Work on beam coherence relates the useful lifetime of an alignment to beamwidth and vehicle motion~\cite{vaCoherence}. Correlation-aware search and adaptive training policies address the resulting trade-off by changing which beams are probed or when training takes place~\cite{wuBandit,hussainAdaptive}. A position estimate can further narrow the search, either through learned associations with earlier beam outcomes or through a local propagation model~\cite{r07_va2019,r09_va2018,wangSituational}. Sub-6 GHz measurements and device orientation provide additional spatial cues~\cite{aliSpatial,alrabeiahSub6,rezaieOrientation}. This motivates our comparison between periodic refresh and single-beam prediction from mobility alone.

\paragraph{Sensing the motion and the channel.}
Learned beamforming and tracking exploit channel or beam observations to follow a moving link~\cite{r08_alkhateeb2018,limTracking,oliveiraTracking}. Roadside radar and vehicle-mounted radar or cameras also provide measurements of the target and its surroundings~\cite{demirhanRadar,luoRadar,osmanCamera}. This broader view motivates multimodal beam prediction and gives a predictor evidence of potential blockage beyond the target's trajectory~\cite{salehiEdge,demirhanIsac,alloulahBeyond,zengFusion}. Vision, LiDAR, and radio signatures have accordingly been studied as inputs for predicting blockage and enabling proactive handoff~\cite{r11_charan2021,charanDynamic,wuLidar,wuSignature}.

Position-aided prediction inherits the errors of its localization system. ATM-SLAM uses temporal visual features to sustain localization in heavy rain, and separate work shows that visual SLAM can fail under adversarial scene changes~\cite{zhuAtmSlam,zhuVisualSlamRobustness}. RF localization has different dependencies. In indoor settings, range-free localization depends on anchor placement~\cite{zhuAnchorLocalization}, while Magneto combines magnetic sensing with Wi-Fi measurements to track people~\cite{songMagneto}. A roadside evaluation would therefore need to report how it obtains motion estimates and quantify their errors. Our simulation supplies position and velocity directly to isolate the value of motion history under geometric beam labeling.

\paragraph{What the evaluation measures.}
SUMO provides repeatable traffic trajectories~\cite{r14_behrisch2011,lopezSumo}. Ray-traced datasets add channel-derived beam labels~\cite{alkhateebDeepmimo,klautauData}, and DeepSense 6G pairs sensor streams with measured links~\cite{alkhateebDeepsense}. Those richer inputs enable tests of GPS error, uncertainty in the antenna position, and shifts between training and deployment conditions~\cite{moraisGps,linsalataAntenna,arnoldBeamBench}. We use a vehicle-ID split within one simulated site to compare a learned motion history with a constant-velocity extrapolator under a common geometric labeling rule.

\paragraph{Prediction in moving networks.}
Low Earth orbit (LEO) networks provide a second setting in which geometry changes during operation. SLASh simulates laser inter-satellite links across orbital shells, and LENS uses orbital traces to evaluate scheduling for continuous observation and tracking~\cite{satSlash,satLens}. Contact geometry also matters when optimizing satellite constellations for quantum communication or studying satellite-to-ground optical links~\cite{satQuantumOpt,satQuantum}. These systems operate at different timescales from terrestrial beam selection, but they illustrate why mobility traces, the prediction horizon, and the cost of refreshing a decision should be specified together. Orbit-level reliability and security also introduce conditions outside the geometric link model, including debris accumulation and risks to ground-facing links~\cite{satDebris,satSecurity}.

\section{System Model}

\subsection{Geometric Codebook}
A fixed base station at $(x_{\rm BS},y_{\rm BS})$ serves vehicles in the $200\times200$ m road grid shown in Figure~\ref{fig:sumo}. The base station is at $(110,90)$ m. We model $N=32$ equally spaced beam directions with centers
\begin{equation}
\phi_k=-\pi+\frac{2\pi k}{N},\qquad k=0,\dots,N-1 .
\end{equation}
Given the vehicle's position at time $t$, we compute its azimuth from the base station as $\theta_t=\operatorname{atan2}(y_t-y_{\rm BS},x_t-x_{\rm BS})$. The geometric oracle assigns the nearest beam center,
\begin{equation}
b_t^*=\arg\min_k|\operatorname{wrap}(\theta_t-\phi_k)|,
\label{eq:oracle}
\end{equation}
where $\operatorname{wrap}$ maps an angular difference to $(-\pi,\pi]$. The target thus changes when the trajectory crosses a codebook boundary. The codebook is an azimuth discretization for the experiment.

\subsection{Rate and Sweep Overhead}
We model aligned SNR at link distance $d$ through log-distance loss with an SNR of 35 dB at $d_0=1$ m and a path-loss exponent of $\eta=2.0$:
\begin{equation}
\mathrm{SNR}_{\rm dB}(d)=35-10\eta\log_{10}(d/d_0).
\end{equation}
After conversion to linear units, we multiply the SNR by $\alpha=0.1$ whenever the selected beam differs from $b_t^*$. The modeled rate is $W\log_2(1+\mathrm{SNR}_{\rm eff})$ with $W=100$ MHz. On a periodic sweep slot, we multiply that rate by $1-\gamma$, with $\gamma=0.15$ denoting the fraction of the slot reserved for training. On intervening slots the sweep policy retains its most recently selected beam. The same wrong-beam penalty applies to every method. This model quantifies the consequences of the beam decision under a common set of assumptions.

\section{Dataset and Prediction Methods}

\subsection{Mobility and the Vehicle Split}
We simulate a bidirectional two-lane street grid with SUMO~\cite{r14_behrisch2011,lopezSumo}. Randomized routes produce trajectories for 182 vehicles sampled once per second. From the resulting mobility trace, we construct $\mathbf f_t=[x_t,y_t,v_{x,t},v_{y,t},s_t,\psi_t]^\top$, where velocity components are finite differences of successive positions, $s_t$ is their magnitude, and $\psi_t$ is the heading reported by SUMO. We compute each beam label with Equation~\ref{eq:oracle}.

We assign vehicle IDs to training and test sets using an 80/20 split before extracting windows. A window contains 10 consecutive observations of one vehicle, and its target is $b^*_{t+1}$ for the slot immediately after the window. This procedure yields 7,780 training and 1,647 test windows. We fit feature normalization on the training set and apply those statistics to the test set. Windows from one vehicle may overlap within a split, and no vehicle contributes windows to both splits.

\subsection{LSTM and Baselines}
Figure~\ref{fig:pipeline} traces the prediction from the parsed mobility record to a beam decision. A single LSTM layer of hidden width 64 encodes the input sequence~\cite{r13_hochreiter1997}. A linear readout maps the final hidden state to 32 logits, and the index with the largest logit becomes the prediction. We train with cross-entropy and Adam at a learning rate of $10^{-3}$ for 50 epochs, with batches of 128~\cite{r15_kingma2015}. Training runs on a CPU.

Last-beam reuse predicts $\hat b_{t+1}=b_t^*$, giving the baseline the previous correct beam as an input. Constant-velocity dead reckoning estimates the next position as $(x_t+v_{x,t}\Delta t,y_t+v_{y,t}\Delta t)$ with $\Delta t=1$ s, then selects the nearest beam to the estimated azimuth. We also evaluate periodic sweeps at $T_{\rm sweep}\in\{5,10,20,40\}$ s. A sweep resets the selected beam to the current geometric oracle and incurs the modeled airtime cost. The three prediction methods have no recurring beam-sweep charge in the rate model.

\section{Evaluation}

\subsection{One-Step Accuracy and Mean Rate}
\begin{figure}[!t]
  \centering
  \includegraphics[width=.95\columnwidth]{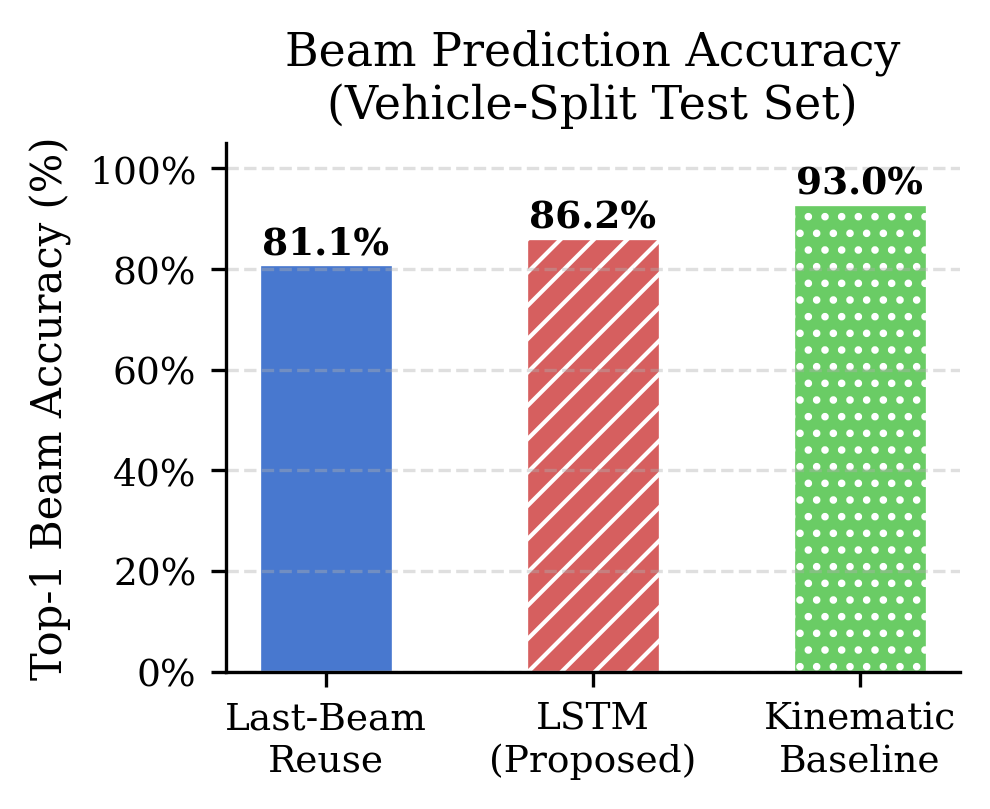}
  \caption{One-step top-1 beam accuracy on held-out vehicles.}
  \Description{Bars show 81.1 percent for last-beam reuse, 86.2 percent for the LSTM, and approximately 93 percent for dead reckoning.}
  \label{fig:accuracy}
\end{figure}

Figure~\ref{fig:accuracy} shows top-1 accuracy on the held-out vehicles. The LSTM scores 86.2\%, an improvement of 5.1 percentage points over the 81.1\% for last-beam reuse. Dead reckoning achieves approximately 93\% accuracy and provides the strongest comparison. Since the label depends on azimuth, accurately extrapolating position on a one-second horizon is sufficient to recover the target beam whenever the projected position stays in the correct sector.

\begin{figure}[!t]
  \centering
  \includegraphics[width=.95\columnwidth]{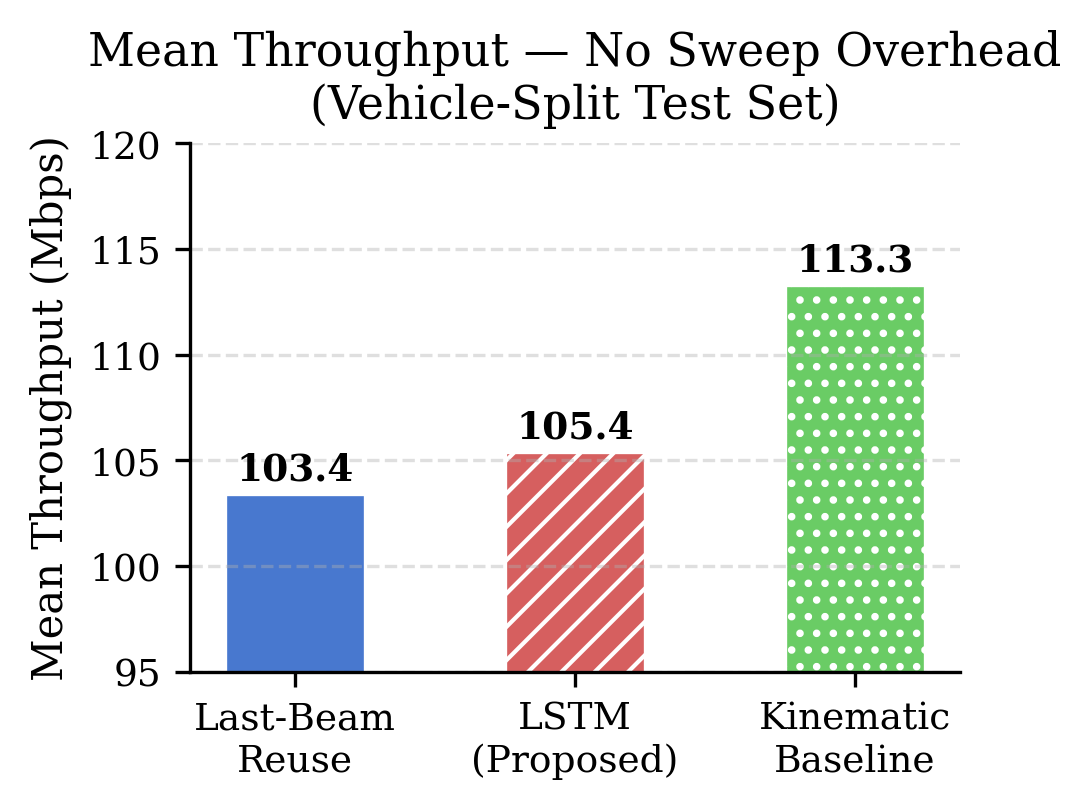}
  \caption{Modeled mean throughput for prediction methods, with no recurring sweep charge.}
  \Description{The mean rates for last-beam reuse, LSTM, and dead reckoning are 103.4, 105.4, and 113.3 megabits per second.}
  \label{fig:throughput}
\end{figure}

Figure~\ref{fig:throughput} shows the modeled rates for the same three methods. The LSTM reaches 105.4 Mbps, 2.0 Mbps above last-beam reuse. Dead reckoning reaches 113.3 Mbps. A wrong prediction at a distant position and one near the base station need not incur the same absolute loss, so accuracy and mean rate capture different effects of beam selection.

\subsection{Periodic Sweep Trade-off}
\begin{figure}[!t]
  \centering
  \includegraphics[width=\columnwidth]{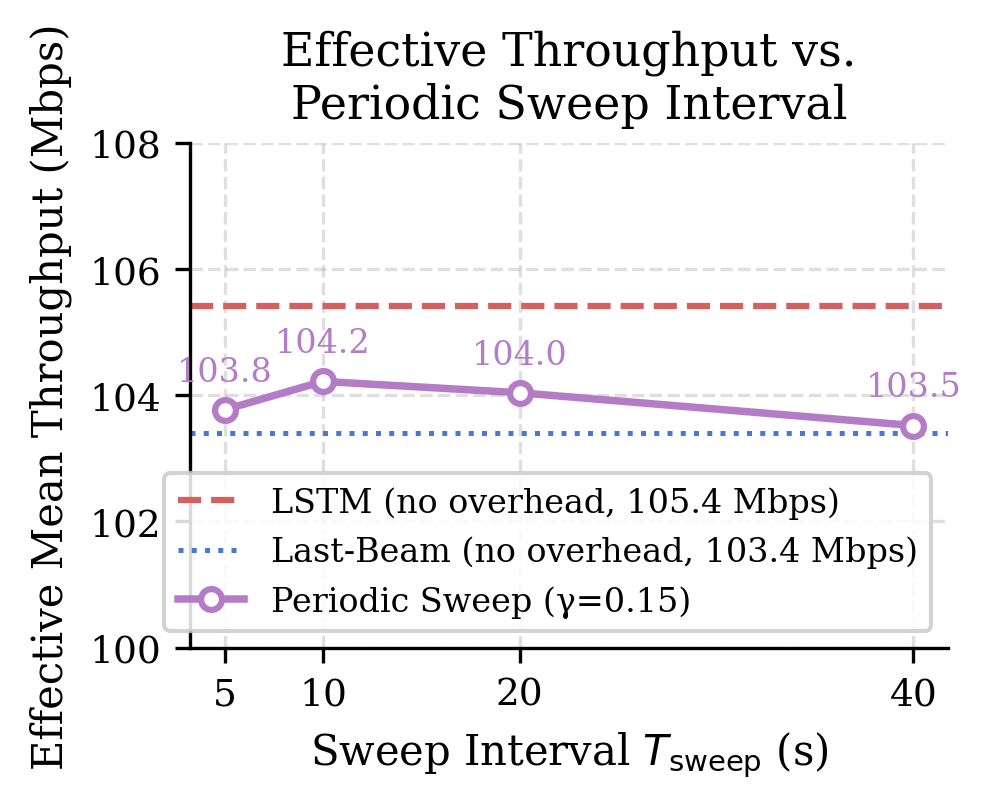}
  \caption{Modeled effective throughput at four periodic sweep intervals. The horizontal lines show the LSTM and last-beam reuse rates.}
  \Description{The periodic sweep peaks at 104.2 megabits per second at 10 seconds. The LSTM and last-beam reference lines are at 105.4 and 103.4 megabits per second.}
  \label{fig:sweep}
\end{figure}

Figure~\ref{fig:sweep} compares the four sweep intervals with the LSTM and last-beam references. The modeled rate is 103.8 Mbps at 5 s, 104.2 Mbps at 10 s, 104.0 Mbps at 20 s, and 103.5 Mbps at 40 s. The best tested periodic setting reaches 1.2 Mbps below the LSTM. The shorter interval charges more slots for training, while longer intervals allow a held beam to become stale. This comparison is conditional on the 15\% sweep-slot cost and on the assumed availability of mobility features.

\section{Limitations and Future Work}

\paragraph{Channel and mobility realism.}
The geometric oracle maps position to a beam without measuring received power. Real channels add blockage, reflections, array response, and time variation, and a single best beam can change even when position changes little~\cite{rappaportModels,rappaportSmall,akdenizChannel,charanDynamic,wuSignature}. A follow-up should compare geometric labels with received-power labels from ray tracing or a measured dataset~\cite{klautauData,alkhateebDeepmimo,alkhateebDeepsense}. It should also vary the forecast horizon and telemetry quality, then hold out roads or sites as well as vehicle IDs. This would test whether learned motion history becomes useful when a one-step constant-velocity estimate is less reliable.

\paragraph{Cost of acquisition and inference.}
A deployment should measure feature acquisition, inference, and recovery latency. Benchmarks and studies of wireless ML or heterogeneous computing motivate reporting the inference platform~\cite{iqbalWireless,ningBenchmark,khatriCompute}. On a shared roadside platform, camera-based parking illustrates a potential competing workload~\cite{zhuVisionParking}. Edge segmentation and multimodal recognition give examples of profiling visual workloads~\cite{songSegmentation,songMultimodal}. Transformers and lightweight beam trackers provide alternatives for testing the same deadline~\cite{r16_vaswani2017,songEdge,kdBeam}. Shorter windows and top-$K$ refinement change the amount of input processing and the cost of correcting errors.

\paragraph{Edge processing at scale.}
Offline processing can batch trajectory windows using approaches studied in parallel data preparation and classification~\cite{songMapReduce,songParallelClass}. Online inference must finish before the next beam decision. Video summarization can reduce the volume of recordings for offline review~\cite{songVideo}. A beam-tracking application would still need to verify that brief turns and blockages survive this reduction. On a shared roadside server, studies of container isolation and microservice security inform how telemetry and inference services can be separated~\cite{songVirtualization,songMicroservices}.

\paragraph{Energy and data movement.}
Satellite systems show how the location of computation changes the cost of telemetry. Energy-aware satellite LoRaWAN studies focus on low-power connectivity, while work on onboard GPU operation calls attention to thermal limits~\cite{satLora,satThermal}. For Earth observation, CoOrbit reduces what satellites retain and downlink by exploiting overlap and temporal redundancy in imagery~\cite{satCoOrbit}. Work on predictive energy management in terrestrial base stations applies mobility information to a different decision, namely when to activate sites or carriers~\cite{zhuBsEnergy}. For a future beam-management implementation, these examples motivate accounting separately for sensor acquisition, compute, and data transmission when comparing vehicle-side and roadside inference.

\paragraph{Mobility telemetry and privacy.}
Reporting vehicle state to the base station consumes airtime, especially if telemetry shares spectrum with other traffic~\cite{songLowPower,zhuCrf,zhuCoexist}. Position reports also disclose trajectory information, a concern related to location privacy in cellular signaling~\cite{song5gPrivacy}. Indoor RF sensing and optical-link studies illustrate other forms of leakage that depend on the transmission medium~\cite{zhuEar,zhuRfPrivacy,songLightThief}. A deployment could compare vehicle-side inference with a base-station predictor using reduced telemetry, measuring accuracy, airtime, and position disclosure for each.

A control path may also use a different radio from the directional data link. Work on ambient LTE, passive ZigBee, and higher-granularity OFDM backscatter illustrates how low-power links can reuse existing transmissions~\cite{zhuLScatter,zhuPassiveZigbee,zhuOfdmBackscatter}. Shared-spectrum systems demonstrate parallel data streams and bidirectional forwarding across heterogeneous radios~\cite{zhuPic,zhuChiron,zhuConcurrent,zhuZigbeeStream}. Other designs embed multiple logical streams in a single channel or in existing traffic~\cite{zhuPmc,zhuEmf}. Delivery timing and reliability also depend on dissemination policy and link correlation~\cite{zhuEct,zhuCdd,zhuConvergecast,zhuLinkCorrelation,zhuWifiAp}. These systems motivate measuring contention and update latency if a separate telemetry channel is introduced. Its availability under interference is also relevant, as prior studies of cross-technology jamming and defenses show~\cite{zhuJammingDefense}. That channel would also need an authentication design appropriate to its radios. Prior work treats device-to-device bootstrapping, asymmetric cross-technology key establishment, and physical-layer authentication as distinct problems~\cite{zhuWire,zhuKeyEstablishment,zhuPhyAuth}.

\section{Conclusion}
On held-out vehicles in a simulated grid, a mobility-history LSTM predicts the next geometric beam with 86.2\% accuracy and delivers 105.4 Mbps of modeled mean throughput. It improves both measures over last-beam reuse and exceeds the best tested periodic sweep by 1.2 Mbps under the specified overhead. Constant-velocity dead reckoning leads at approximately 93\% accuracy and 113.3 Mbps. Its performance makes it the baseline to retain when testing predictive beam management under measured channels, noisy mobility observations, and longer horizons.

\bibliographystyle{ACM-Reference-Format}
\bibliography{references}
\end{document}